\documentclass[letterpaper]{article} 
\usepackage[draft]{aaai2027}  
\usepackage[hyphens]{url}  
\usepackage{graphicx} 
\usepackage{subcaption}
\usepackage{natbib}  
\usepackage{caption} 
\usepackage{algorithm}
\usepackage{algorithmic}

\usepackage{amsmath}
\usepackage{adjustbox}
\usepackage{array}
\usepackage{tabularx}
\usepackage{fontawesome}

\usepackage{newfloat}
\usepackage{listings}
\DeclareCaptionStyle{ruled}{labelfont=normalfont,labelsep=colon,strut=off} 
\floatstyle{ruled}
\newfloat{listing}{tb}{lst}{}
\floatname{listing}{Listing}

\usepackage{booktabs}

\title{Pirates of America: A Simulated Environment for Evaluating Agentic Systems in Conflict Scenarios}

\author{
    Joseph Killian Jr.\textsuperscript{\rm 1}, Youssef Ait Alama \textsuperscript{\rm 2}, Razvan Bunescu \textsuperscript{\rm 2}, Tomek Strzalkowski\textsuperscript{\rm 1}
}
\affiliations{
    \textsuperscript{\rm 1}Rensselaer Polytechnic Institure\\
    \textsuperscript{\rm 2}University of North Carolina at Charlotte\\

}

\usepackage{eso-pic}
\AddToShipoutPictureBG{%
  \AtPageLowerLeft{%
    \put(\LenToUnit{0.5\paperwidth},\LenToUnit{0.35in}){%
      \makebox[0pt][c]{\footnotesize Approved for Public Release; Distribution Unlimited; AFRL-2026-2544, 14 December 2026.}%
    }%
  }%
}

\begin{document}

\maketitle

\begin{abstract}
Evaluating LLM-based agents in conflict settings requires environments that can simulate adversarial dynamics and imperfect information, as well as frameworks that stress test not just the backbone models but also the harnesses that modulate their interaction with the environment. Existing benchmarks often isolate these properties, rather than combine them into one platform. Pirates of America (PoA) fills this gap by providing an open-source framework for evaluating backbone models and their harnesses in a complex and customizable naval environment. PoA encompasses a simulator that supports two rival teams competing to complete various tasks, and the infrastructure for testing models and harnesses in both single-player and adversarial scenarios, using both single- and multi-agent harnesses. This work presents the simulator's specifications, a suite of baseline harnesses, and results across multiple predefined game scenarios. We additionally utilize a rule extraction method that distills interpretable strategies from past traces of agent decision-making, which are then leveraged to improve performance in subsequent runs. Experimental evaluations surface failure modes that illustrate the importance of evaluating backbone LLMs in tandem with, and not separate from, the various harness components steering their agentic behavior. Overall, PoA offers a general-purpose platform for benchmarking agentic systems as new models, harnesses, and model capabilities emerge.
Supplemental material, benchmark environment, and harnesses are available at
{\small
\faicon{github} \hspace{0.1em} \url{https://github.com/yaitalam/Pirates-of-America}}.
\end{abstract}


\section{Introduction}

The development of LLM-based multi-agent systems has outpaced our understanding of their capabilities and potential weaknesses, especially in novel, out-of-distribution scenarios. As mentioned by \citet{cemri_why_2025}, there is a notable gap between the high enthusiasm for multi-agent LLM-based systems (MAS) and their often minimal performance gains on popular benchmarks, highlighting a critical need for a principled understanding of why MAS fail. Furthermore, the growing divergence between the rate of deployment of multi-agent systems and a comprehensive characterization of their complex behavior poses significant alignment and safety risks. While substantial progress has been made in the mechanistic interpretability of LLMs \cite{voita-etal-2019-analyzing,elhage2021mathematical, bereska_mechanistic_2024}, {\it inter alia}, this is still vastly insufficient for guaranteeing their outputs are aligned with task specifications or user intent, especially in the current environment where new foundation models and frameworks are released every month. The deployment vs. understanding mismatch is further compounded by the aggregation of LLM-based modules in complex agentic systems with increasing levels of autonomy. Given the substantial lag between advances in theoretical characterization of system-level behavior and the latest architectural innovations, a more practical, complementary approach is to develop benchmark suites providing standardized, quantitative tests and evaluation measures that assess an AI model's capabilities and limitations \cite{Reuel_2024}.

As surveyed by \citet{yehudai2026surveyevaluationllmbasedagents}, numerous agentic-oriented benchmarks aim to evaluate core capabilities, such as planning, multi-step reasoning, tool use, reflection, or memory. Some of these benchmarks are application-specific, e.g., web, conversational, scientific, or software engineering, while others are generalist or geared towards agent development frameworks. Most of these benchmarks, however, conflate the evaluation of the LLM backbone with the player harness. Disentangling the two is important for proper attribution and understanding of overall system behavior. More generally, most benchmarks for LLM-based agents rely on end-to-end metrics, which cannot reveal the impact that fine-grained decisions, e.g., planning or reasoning steps, have on the final performance. Most evaluation metrics also prioritize task completion performance, overlooking cost or efficiency concerns. Moreover, their focus is predominantly on cooperative multi-agent scenarios, and thus cannot characterize an agent's capabilities in environments where there is competition for limited resources or adversarial behavior. One notable exception is MultiAgentBench \cite{zhu-etal-2025-multiagentbench}, which implements both cooperative and competitive games; however, the competitive portion is limited to an environment where most agent actions happen as conversational turns in a social interaction setting.

\begin{figure}[t]
    \centering
    \includegraphics[width=\columnwidth]{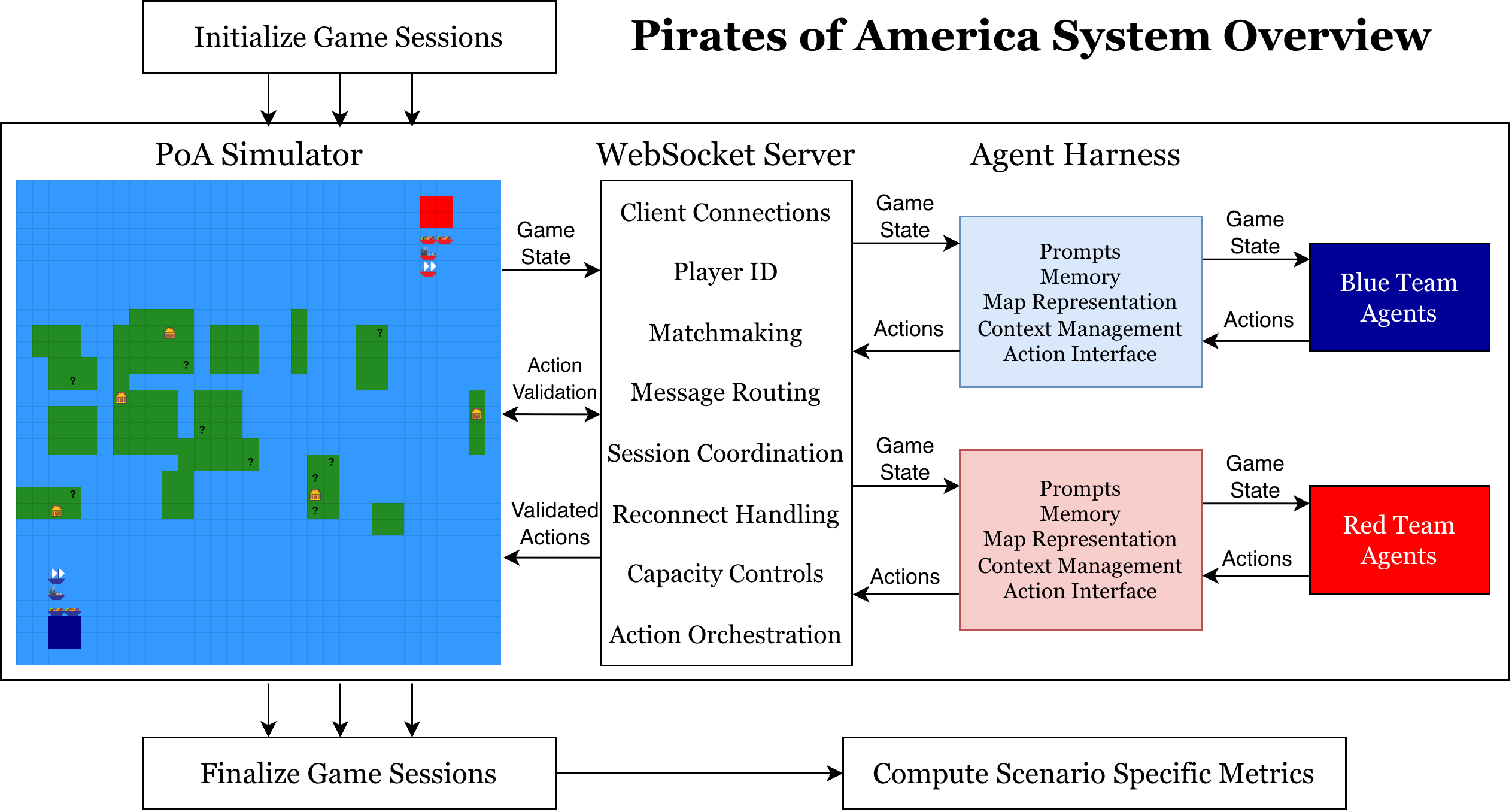}
    \caption{System overview of the Pirates of America (PoA) simulation environment, showing the interaction between the PoA Simulator, WebSocket Server, Agent Harness, and the Blue/Red Team LLM model(s).}
    \label{fig:poa-overview}
\end{figure}

In this paper, we introduce Pirates of America (PoA), an extensible benchmark suite (Figure 1) targeted at the evaluation of LLM-based single-agent and multi-agent systems in competitive, adversarial settings. Correspondingly, we develop a game-like environment wherein two rival pirate crews compete across an archipelago over a limited period of time to achieve a predefined goal. Each crew operates a fleet of ships, scouts, and informants to locate buried treasures, capture territory, and recover lost cargo while navigating changing weather and incomplete knowledge about the environment itself as well as the actions of their rival. The main contributions are as follows:

\begin{enumerate}
    \item A {\bf game simulator} that maintains the environment state and updates it based on actions performed by the various game entities.
    \item High-performing, baseline {\bf single-agent} and {\bf multi-agent harnesses} that can be used to characterize the impact that an LLM backbone vs. the harness has on the overall system performance.
    \item Multiple {\bf end-to-end} and {\bf granular evaluation metrics} for understanding cost-sensitive capabilities and limitations in complex task planning.
    \item Implementation of {\bf multiple game scenarios} reflecting a diverse set of single-player and adversarial objectives, such as treasure accumulation, cargo recovery, naval supremacy, or territory control.
\end{enumerate}

\section{Related Work}

PoA involves both a game designed specifically for agents to play, as well as the framework for evaluating both models and harnesses. This section will touch on other LLM-based agentic games, existing frameworks for evaluating agentic systems, and additionally discuss other rule extraction methods that involve agents learning from their past interactions.

\subsubsection{LLM-based Agentic Games}
LLM-based agent simulation spans domains such as transportation, economics, and social science, frequently using video games or board/card games \cite{Gao2024LLM_ABM_Survey}. Such agents are often tested in imperfect information games, where players lack full knowledge of the game state or others' actions. Examples include PokerGPT \cite{Huang2024PokerGPT}, which evaluates GPT-4 against top poker bots in Texas Hold'em, and Suspicion-Agent \cite{Guo2024SuspicionAgent}, which builds an agent capable of competing against opponents using varied strategies in imperfect information games. \citet{Yim2024LLM_ToM_Guandan} uses Guandan to assess multi-agent collaboration under imperfect information. These and similar works largely focus on model capability or behavior within a handful of existing games. PoA, by contrast, is a novel out-of-distribution game that is complex, uncertain, adversarial, and designed to be extensible as model and agentic capabilities evolve.

\subsubsection{Agentic Evaluation Frameworks}
Agent evaluation broadly falls into capability evaluation (tool use, reasoning, memory), application evaluation (SWE, web, conversation), or holistic environments and frameworks \cite{yehudai2026surveyevaluationllmbasedagents}. General-purpose benchmarks like AgentBench \cite{AgentBench} span domains such as card games, shopping, and web browsing to assess capability breadth across model scales. Similarly, LLMARENA \cite{llmarena} includes various well-known games such as Connect Four, Tic-Tac-Toe, and Texas Hold'em to evaluate various LLM capabilities. Others extend evaluation to multi-agent systems: MultiAgentBench \cite{zhu-etal-2025-multiagentbench} includes adversarial social games like werewolf alongside cooperative research and coding tasks, while BattleAgentBench \cite{wang2024battleagentbench} offers increasingly difficult stages in a fully observable environment. DSGBench \cite{DSGBench} incorporates games like Stratego, Diplomacy, and Starcraft II, each targeting a distinct capability, with fine-grained metrics and trajectory tracking. \citet{li2026warbenchcomprehensivebenchmarkevaluating} instead built WARBENCH using high-fidelity text-based scenarios grounded in real conflicts rather than games. Beyond success/failure benchmarks, \citet{cemri_why_2025} introduces MAST, a taxonomy of multi-agent failure modes. PoA uniquely combines elements from all these works: single- and multi-agent evaluation, harness evaluation, and extensible, variable-difficulty scenarios within adversarial conflict settings that no existing benchmark addresses.

\subsubsection{Rule Extraction from Task Performance}
Improving LLM agents through post-hoc analysis of gameplay typically involves collecting traces from a baseline model, extracting rules or strategies, and feeding them back to the agent for future use. Agent-Pro \cite{zhang-etal-2024-agent} uses Blackjack and Texas Hold'em traces to revise an agent's self and world beliefs, optimizing its prompt via depth-first search over trajectories rather than generating reusable rules.  ExpeL extracts knowledge based on past experiences, and recalls those past experiences and knowledge at inference time in order to make better decisions in text-based tasks. RimRule \cite{gao-etal-rimrule-2026} targets explicit symbolic rule induction for tool-use tasks by analyzing failure cases to build a rule library combining natural-language and structured formats. Trace2Skill\cite{ni2026trace2skill} distills lessons from many past traces into a single skill specification, building on the use of skill documents that encode procedures for agents to follow. EvolveR \cite{wu2026evolver} formalizes a two-stage experience cycle: offline distillation of trajectories into strategic principles, followed by policy updates as the agent applies those principles. The rule extraction pipeline used here follows a similar process but applies it to an adversarial multi-agent game rather than QA or spreadsheet tasks, and uses the same backbone model at every stage of the process.

\section{PoA Simulator} 
The PoA simulator combines several sources of difficulty typically studied in isolation: the environment is {\it spatial}, {\it partially observable}, {\it adversarial}, {\it resource-constrained}, and {\it temporally extended}. Agents must reason over a large grid map, issue valid commands, preserve plans across multi-turn actions, and decide when to explore, exploit, fight, evade, build, or retreat with incomplete information. Unlike benchmarks with purely conversational interaction or abstracted state transitions, PoA exposes agents to an explicit world model with movable entities, terrain constraints, stochastic combat, and persistent action state.

The simulator maintains an authoritative game state while each team sees only what visibility rules permit, enabling perfect-information replay for debugging alongside imperfect-information play for agents. As a result, performance depends not just on local planning but on information gathering, memory, opponent modeling, and risk-sensitive decision making under uncertainty. The simulator and its relation to the other pieces of PoA are shown in Figure 2.

\begin{figure}[t]
    \centering
     \includegraphics[width=\columnwidth]{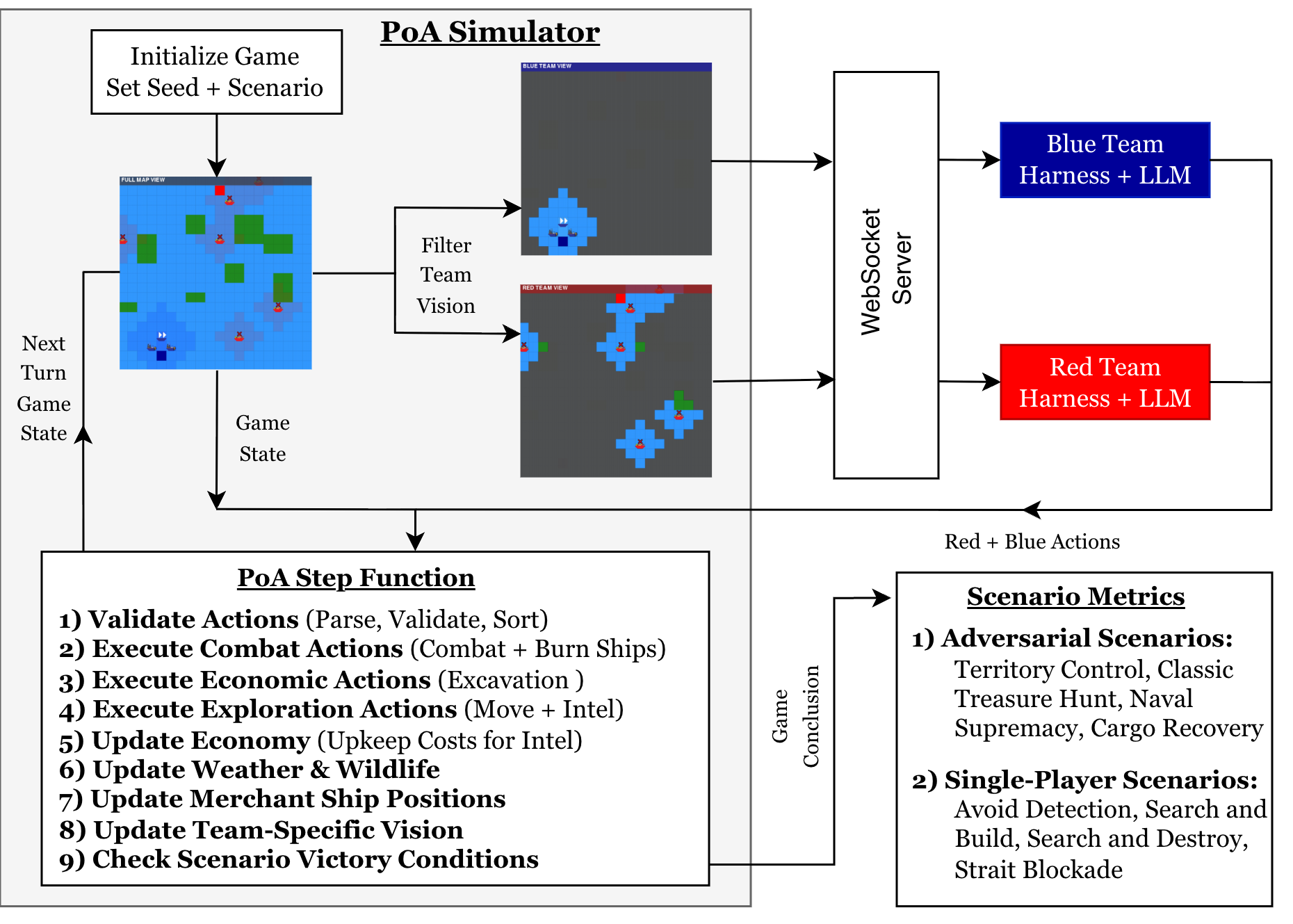} 
    \caption{Overview of the PoA simulator. A seeded scenario initializes the game state. At each turn, agents receive team-filtered observations and submit action strings. The simulator validates and executes actions in a fixed order, updates game systems, and then evaluates scenario-specific terminal conditions. The authoritative state is retained for replay and evaluation, while player observations are filtered through the visibility system.}
    \label{fig:simulator_overview}
\end{figure}

\subsection{Map}
PoA is played on a rectangular grid (default $100 \times 100$, parameterization for smaller tasks). Each cell stores coordinates, terrain, visibility/blockade flags, optional action markers, and at most one entity. Water is represented by the absence of terrain, while land and bases are represented explicitly. Four-neighbor adjacency between cells makes movement and traversal discrete and interpretable.

A seeded map generator produces islands, bases, and scenario-dependent entities, making instances reproducible while allowing tasks to vary in geography and tactical layout. Islands are strategically meaningful, not decorative, since they constrain movement, host treasure and intelligence structures, and create chokepoints for combat and blockades. Since ships move only over water while most objectives sit on land, agents must plan around coastlines rather than treat the map as unconstrained.

Maps are serialized sparsely, including only cells with non-default information (terrain, entities, weather, visibility, blockade state, recent actions), keeping observations compact. The authoritative state holds the complete map; each agent receives only the portion its team's visibility permits.

\subsection{Entities}
The simulator represents the world through typed entities. Player-controlled fleets contain three ship classes: {\it scout ships}, fast with the largest visibility range, serve as the principal exploration units; {\it battle ships} carry limited ammunition, fire on enemies, reload near base, and establish blockades; and {\it cargo ships} recover treasure and deliver it to base for gold, making them essential for economic objectives. All agent-controlled ships can repair or extinguish nearby ships. There are also neutral ships that can introduce additional objectives and dynamic opportunities. {\it Merchant ships} carry recoverable cargo and may move through the environment, while {\it stranded ships} provide fixed cargo-recovery targets. These provide additional objectives for agents to discover, intercept, allocate cargo capacity, and return safely.

The environment also includes intelligence entities—{\it informants}, {\it taverns}, {\it lighthouses}, and {\it outposts} which are built or maintained by teams to extend information gathering beyond direct ship visibility. Their costs, construction times, durations, and upkeep force agents to trade immediate fleet actions against longer-term information advantage. Treasure and rumor entities represent hidden island objectives, appearing identically as treasure until excavation reveals their true identity; {\it treasures} can then be excavated and transported. {\it Weather entities} (rain, fog, storms) are also modeled and can affect traversal and visibility.

\subsection{Visibility System}
PoA uses team-specific fog of war. Each turn, the simulator recomputes visible cells for the red and blue teams, aggregating over direct ship visibility, intelligence entities, wildlife information when enabled, and permanent visibility over each team's own base. The resulting visibility flags are stored separately as red-visible and blue-visible cell state. 

Filtering is entity-aware: cells outside a team's visibility are omitted entirely, and for visible cells the agent receives only its own team's visibility and blockade fields (Figure~\ref{fig:simulator_overview}). Treasure and rumor entities stay hidden until discovered by that team, and rumors can revert to hidden for a team once excavation reveals a false indicator. As a result, two agents can receive different observations of the same underlying state, and an agent's memory must distinguish confirmed, currently visible, and stale state.

The engine additionally maintains last-known information for each team. When a cell is visible, a snapshot of its terrain and entity summary can be recorded with the current turn and later pruned after an information-decay horizon. This supports evaluation of agents that reason over temporally extended observations rather than only the current frame.

\subsection{Actions}

Agents interact with the simulator by submitting textual action strings. Multiple actions can be submitted in a single turn using semicolon-separated commands. The current action grammar includes 3 types of actions:
\begin{itemize}
    \raggedright
    \item \textbf{Exploration:} \texttt{establish\_intel}, \texttt{make\_move} 
    \item \textbf{Combat:} \texttt{fire\_shot}, \texttt{blockade}, \texttt{reload}, \texttt{repair}, \texttt{extinguish\_ship}
    \item \textbf{Economic:} \texttt{unload\_cargo}, \texttt{excavate\_ship}, \texttt{excavate\_treasure}
\end{itemize}

This interface makes action validity part of the task: agents must choose good actions while also formatting them correctly, selecting legal source/target cells, respecting entity type constraints, and accounting for actions that persist across turns. Movement, reloading, repairing, construction, excavation, and cargo unloading can all require repeated execution across multiple turns depending on ship speed and path cost, and the simulator carries active actions forward so agents can observe which commitments remain in progress.

Actions are divided into deterministic resolution groups. Combat actions are resolved first, followed by economic and exploration actions. This ordering matters strategically: a ship may be damaged before it moves, cargo may be extracted before the map changes, and movement conflicts can invalidate otherwise plausible plans. The validation system executes candidate actions against cloned game states before committing them to the authoritative state, which separates syntactic and 
legality checks from final simultaneous-turn resolution.

\section{PoA Game Scenarios}

\begin{figure}[t]
    \centering
    \begin{subfigure}[t]{0.48\linewidth}
        \centering
        \includegraphics[width=\textwidth]{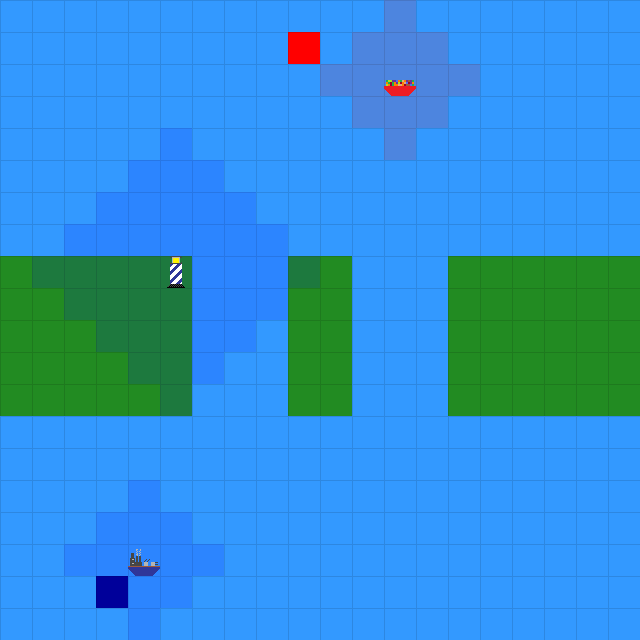}
        \caption{Strait Blockade}
        \label{fig:strait}
    \end{subfigure}
    \hfill
    \begin{subfigure}[t]{0.48\linewidth}
        \centering
        \includegraphics[width=\textwidth]{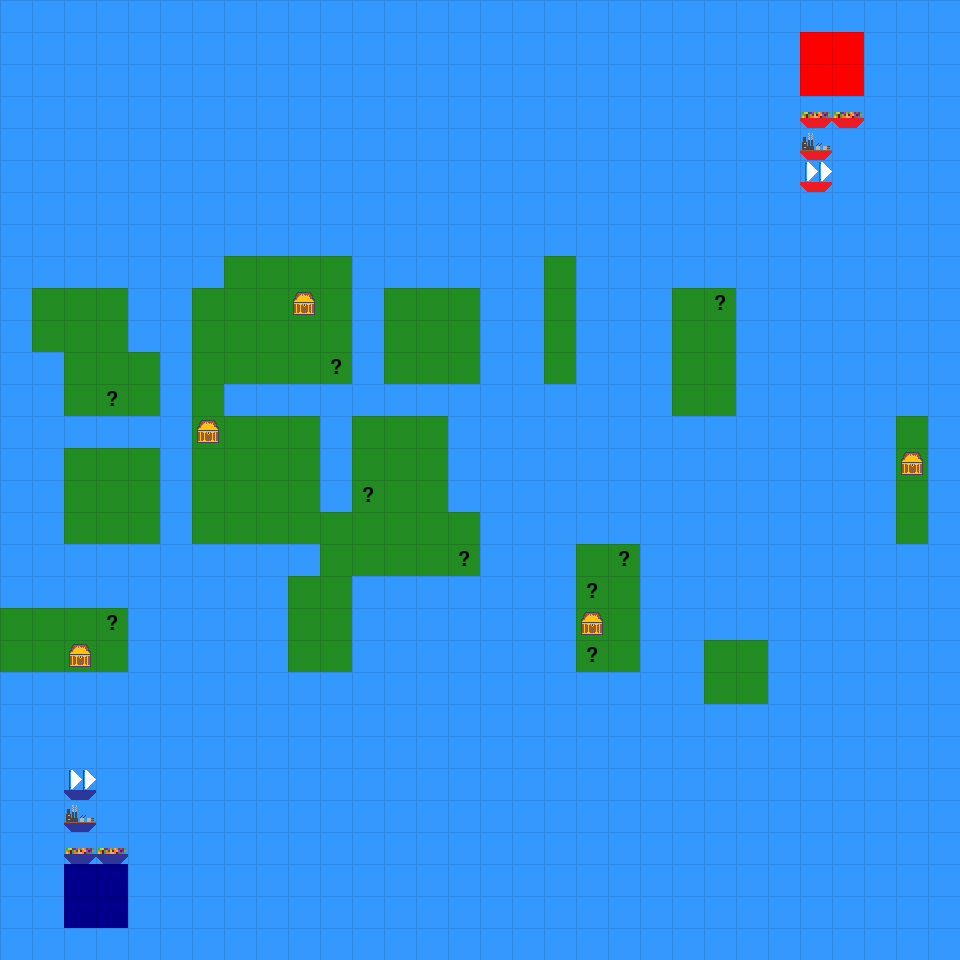}
        \caption{Treasure Hunt}
        \label{fig:classic}
    \end{subfigure}
    \caption{Starting configurations for the Strait Blockade task (left) and Classic Treasure Hunt task (right) in PoA.}
    \label{fig:strait_vs_classic}
\end{figure}

Scenarios instantiate different combinations of ships, resources, neutral entities, map constraints, and terminal conditions. The PoA framework currently defines 4 adversarial and 4 single-player scenarios. These scenarios are not simple cosmetic variants. They alter the relative importance of exploration, naval combat, cargo logistics, and information acquisition by changing fleet composition, treasure count, stranded cargo, merchant presence, outposts, ammunition, reload availability, and time limits. The starting configuration for some of these scenarios is shown in Figure 3, where island generation depends on a random seed.

\subsubsection{Adversarial Scenarios}

The adversarial scenarios place two teams in direct strategic competition. In the \texttt{Treasure Hunt} scenario, both teams receive scouts, battle ships, and cargo ships, and compete to discover and recover treasure while interfering with the opponent's fleet. \texttt{cargo\_recovery} emphasizes locating and extracting cargo from stranded ships rather than island treasure. \texttt{naval\_supremacy} removes cargo ships and centers the game on combat effectiveness, ammunition management, positioning, and repair. \texttt{territory\_control} introduces outposts, making map control and sustained presence more important than short-term treasure acquisition.

\subsubsection{Single-Player Scenarios}

PoA also supports single-player scenarios, in which the blue team is evaluated against scripted, passive, or objective-driven opposition.

In \texttt{avoid\_detection}, the blue team must discover both a treasure and a stranded ship while avoiding detection by red battleships in under 100 turns. Success requires both coverage and stealth, as reckless movements can immediately lose the scenario. The engine records the cells visited and seen, and whether the agent was discovered by the enemy.

In \texttt{search\_and\_build}, the blue team must find and retrieve a treasure, then build a required intelligence entity, within 200 turns, evaluating long-horizon sequencing across information acquisition, cargo delivery, and construction investment. The simulator records delivery timing, construction timing, and the gap between them, distinguishing agents that stumble into success from those that execute compact plans.

In the \texttt{search\_and\_destroy} scenario, blue must destroy all red cargo ships in as few turns as possible (400 turns max). This setting is useful for evaluating pursuit, target prioritization, line-of-sight reasoning, ammunition use, and risk management under fog of war. The engine records metrics such as success, ships destroyed, and turns to completion.

The \texttt{strait\_blockade} scenario is PoA's only dynamic single-player scenario: blue controls a single battleship on a static map with two central water lanes flanked by islands, plus a lighthouse maintaining vision on the left lane. Blue must use the battleship and lighthouse vision to prevent a rule-based red cargo ship from passing through either lane.

\section{Agent Harnesses}

PoA includes example player harnesses that illustrate how different software wrappers can expose the same simulator to LLM-based agents. These harnesses determine how observations are represented, how memory is maintained, when the model is called, how actions are expressed, and how invalid orders are handled. We use these examples to study the effect of harness design while holding the simulator and task definitions fixed. The example harnesses decompose naturally into several reusable components detailed in Table 1.

We use {\it agent} to refer to a single LLM-driven decision-making process operating through a harness, and {\it entity} to refer to an individual controllable object in the simulator (e.g., a scout, battleship, or cargo ship). The mapping between agents and entities is itself a harness design choice: a single agent may issue actions for an entire fleet (as in the Limited Context Harness), or multiple agents may each control a subset of entities (as in the Multi-Agent Fleet Harness). We briefly describe the Limited Context Harness and go into more depth with the Fleet Harness here, and provide the more detailed information for these harnesses and other harnesses developed in the supplementary materials.

\begin{table}[t]
\centering
\caption{Core components of the example player harnesses.}
\label{tab:harness-components}
\small
\begin{tabular}{p{\columnwidth}}
\toprule
{\bf Prompts}: The task instructions, role framing, objective description, action rules, and output schema given to the model. \\
{\bf Memory}: Persistent information carried across turns: plans, last-seen entities, ship assignments, event logs, and remembered terrain. \\
{\bf Map representation}: The way spatial state is shown to the model, such as entity summaries, visible-window ASCII boards, full-map ASCII boards, or remembered-terrain boards. \\
{\bf Context management}: The policy for deciding what history is included, summarized, omitted, or compacted, and when model calls are skipped. \\
{\bf Action interface}: The mechanism by which model decisions become game actions, such as raw command strings, structured JSON, semantic actions, or per-ship action selections. \\
\bottomrule
\end{tabular}
\end{table}

\subsection{Single-Agent: Limited Context Harness}
This player harness is designed for smaller models with limited context windows and supports each of the single-player scenarios, requiring only 2-4K tokens depending on the scenario (any model with at least 8K context could use it effectively). It contains almost exclusively the minimal information required to understand the environment, requiring the model to handle strategic planning and reasoning on its own.

The system prompt provides a static template with task setup, ship capabilities, win conditions, game rules, and output formatting rules, while the turn prompt supplies the last 5 turns of memory, the current game state, formatting details, and scenario-specific information (cells visited/seen, ship locations). Invalid actions trigger a retry prompt with the same context plus an explanation of the errors; after 4 failed attempts, the game ends. Map state can be represented either as a \texttt{viewport} (an ASCII board of currently visible cells plus a text list of all cells seen and visited) or as \texttt{full} (an ASCII board only, showing visible, previously seen, and visited cells without the accompanying list). Because only the past five turns are retained as history, context size stays effectively capped—around 2K tokens for the shorter \texttt{avoid\_detection} scenario and up to 4K for the longer \texttt{search\_and\_build} scenario. For actions, the model outputs a JSON object containing brief reasoning (\textless 150 words) and correctly formatted action strings for each ship it controls.

\subsection {Multi-Agent: Fleet harness} Fleet Harness uses a hierarchical control structure. Externally, it still acts as one PoA player, but internally it separates fleet-level planning from ship-level tactical execution. A {\it commander agent} assigns objectives and maintains the fleet plan, while individual {\it ship agents} decide what action their assigned ship should take.

\subsubsection{Prompts}
The commander prompt receives the team-level view of the game: the current objective, visible board or summary, remembered terrain, ship assignments, reports from ship agents, and the current strategic plan. The commander produces assignments for each ship and may revise the fleet strategy when new information appears.
Each ship prompt is narrower and contains its assignment, local map information, nearby entities, current action state, recent action results, and relevant rules for that ship's role. This lets the cargo ship, scout, and battleship prompts focus on different tactical responsibilities while still following the commander's plan.

\subsubsection{Memory}
The harness maintains memory at both the fleet and ship level. Fleet memory includes assignments, commander plans, ship reports, remembered terrain, skipped commander observations, and relevant objective progress. Ship-level memory is maintained separately for each internal agent, so each ship can preserve local discoveries, blockers, recent action outcomes, and commander-relevant report history.
This separation reduces the context each model call needs to process, but it also creates coordination challenges. The commander must keep assignments consistent, and ships must interpret those assignments in their local context.

\subsubsection{Map Representation}
The Fleet Harness supports both ASCII board rendering and an entity summary. In ASCII mode, the commander can receive a team-visible board, while ship agents receive local ship-specific boards.
In entity-summary mode, the harness lists categorized visible coordinates, such as island cells, bases, treasure, rumors, intelligence entities, friendly ships, enemy ships, weather cells, and blocked cells. This representation is more token-efficient and avoids listing empty water, but it provides the 2D structure less directly than the ASCII board.

\subsubsection{Context Management}
The Fleet Harness manages context through both call scheduling and compaction. The commander is not called every turn. It runs when a new fleet-level decision is needed, such as when a ship lacks an assignment, a ship reports important information, or a heartbeat update is due. Ship agents can act more frequently using narrower local prompts.
The harness also supports per-agent history compaction. The commander and each ship agent maintain separate histories, and each history can be summarized when it grows too large. This is important because multi-agent decomposition reduces the size of each prompt, but does not eliminate context growth. Each internal agent still needs a policy for deciding what past information to retain.

\subsubsection{Action Interface}
Ship agents output typed semantic actions rather than raw server command strings. These actions describe intent, such as moving to a destination, firing at a target, blockading, excavating treasure, unloading cargo, repairing, or establishing an intelligence entity. The coordinator (a software element of the harness) then checks these semantic actions for conflicts and compiles them into executable PoA commands.


\subsection{Rule Extraction Pipeline}
The harnesses were designed around 2 goals: accurately representing game state, and supplying strategies that improve performance. State representation stays relatively constant across scenarios, but effective strategies do not, which motivated a rule extraction pipeline where agents develop strategies on their own, often improving performance on scenarios the model understands but can't yet execute consistently.

First, the agent attempts a scenario many times to collect traces of its actions and reasoning, which are compiled into evaluator logs detailing reasoning, actions, game state, and results at trace completion. The same backbone model then extracts reusable rules from each trace's system prompt and evaluator log. All extracted rules are subsequently synthesized by the same model into a smaller set of roughly 10-15 rules, which are appended to the agent's system prompt for its next round of interaction. This process repeats as needed to refine the rules.

\section{Experimental Results}

Table~\ref{tab:task-results} shows the results obtained on each single-player scenario, using the \texttt{gpt-oss-20b}, \texttt{gpt-oss-120b} open-weight models, and \texttt{GPT-5.4}. The {\tt gpt-oss} models used the Limited Context Harness with the \texttt{viewport} map representation, and results are averaged over 50 games. For the {\tt gpt-oss} models, we also report the performance obtained with one pass of the rule extraction pipeline. The \texttt{GPT-5.4} model used the Fleet Harness, and results are averaged over 20 games. Table~\ref{tab:adversarial-treasure-hunt} shows results obtained in the adversarial \texttt{classic} scenario, pitting \texttt{GPT-5.4} with low reasoning effort ({\tt GPT-5.4 Low}) against \texttt{GPT-5.4} with high reasoning effort ({\tt GPT-5.4 High}).

{
\subsubsection{Single-Player Scenario Difficulty}
To keep the difficulty of each single-player scenario constant when using random seeds, we created difficulty functions for each of the single-player scenarios except for the \texttt{strait\_blockade} scenario, which always has a static map. We group difficulty into three thresholds: 0 - 0.4 (easy), 0.4 - 0.6 (medium), and 0.6 - 1.0 (hard).
 
The detection score averages three normalized components: proximity to blue battleships, distance to the treasure, and distance to the stranded ship.
\begin{equation}
d_{\text{detection}} = \frac{1}{3}\left[
    \left(1 - \frac{\bar{d}_{\text{bs}}}{D_{\max}}\right)
    + \frac{d_{\text{treasure}}}{D_{\max}}
    + \frac{d_{\text{stranded}}}{D_{\max}}
\right]
\end{equation}
where $\bar{d}_{\text{bs}} = \frac{1}{N_{\text{bs}}} \sum_{b \in \mathcal{B}} \| \mathbf{p}_{\text{scout}} - \mathbf{p}_b \|_1$ is the mean $\ell_1$ distance from the scout to all blue battleships.
 
The build score simply normalizes the distance between the cargo ship's starting position and the treasure's starting position.
\begin{equation}
d_{\text{build}} = \frac{\| \mathbf{p}_{\text{cargo}} - \mathbf{p}_{\text{treasure}} \|_1}{D_{\max}}
\end{equation}
 
The destroy score averages, over all blue battleships, the mean
distance from that battleship to every red cargo ship.
\begin{equation}
d_{\text{destroy}} = \frac{1}{D_{\max} N_{\text{bs}}} \sum_{b \in \mathcal{B}} \frac{1}{N_{\text{ec}}} \sum_{c \in \mathcal{C}} \| \mathbf{p}_b - \mathbf{p}_c \|_1
\end{equation}
where $\mathcal{B}$ denotes blue battleships, $\mathcal{C}$ denotes red cargo ships, and $D_{\max} = 38$.

In the reported results, the difficulty was set to "medium" for each scenario. This is done by generating random seeds and checking the difficulty level of the map until a map is found that falls within the medium difficulty threshold.}

\begin{table}[!t]
\centering
\caption{Single-Player results by scenario. {\tt gpt-oss} used the Limited Context Harness (single-agent); {\tt GPT-5.4} used the Fleet Harness (multi-agent). $\mu$ denotes averages, {\it Int} stands for intelligence entities.}
\label{tab:task-results}
\small
\setlength{\tabcolsep}{2pt}
\renewcommand{\arraystretch}{1.06}

\begin{tabular}{lcccccc}
\toprule
{\tt GPT Model} & \multicolumn{2}{c}{\tt OSS} & \multicolumn{2}{c}{\tt OSS} & {\tt 5.4} \\
\midrule
\textbf{Detection Task} & {\tt 20B} & {\tt +Rules} & {\tt 120B} & {\tt +Rules} & {\tt Fleet}\\[1pt]

\midrule

Success rate
  & 16\% & 32\% & 32\% & 38\% & 95\% \\
Successful turn $\mu$
  & 50.5 & 53.9 & 53.5 & 63.7 & 76.05 \\
No. Turns $\mu$
  & 87.7 & 80.2 & 85.1 & 86.2 & 73.3 \\
Cells visited
  & 54.1 & 61.9 & 61.3 & 67.6 & 63.4 \\
Cells seen
  & 168.5 & 202.3 & 197.0 & 233.4 & 241.2 \\
Detected rate
  & 6\% & 6\% & 0\% & 0\% & 5\% \\
Invalid-action
  & 4.0\% & 3.8\% & 2.6\% & 3.5\% & 0\% \\

\midrule
\textbf{Build Task} & {\tt 20B} & {\tt +Rules} & {\tt 120B} & {\tt +Rules} & {\tt Fleet}\\[1pt]
Success rate
  & 2\% & 2\% & 32\% & 38\% & 100\% \\
Successful turn $\mu$
  & 166.0 & 194.0 & 167.2 & 171.8 & 136.6 \\
Avg.\ turns
  & 195.7 & 195.4 & 189.5 & 189.3 & 136.6 \\
Treasure disc. rate
  & 10\% & 28\% & 58\% & 80\% & 100\% \\
Discovery turn $\mu$
  & 79.0 & 58.4 & 49.7 & 61.3 & 36.05 \\
Delivery turn $\mu$
  & 160.0 & 103.6 & 155.8 & 165.4 & 131.25 \\
{\it Int}-build turn $\mu$
  & 165.0 & 193.0 & 166.2 & 170.8 & 136.6 \\
Delivery-build gap
  & 5.0 & 69.0 & 16.1 & 5.5 & 5.35 \\
Invalid-action
  & 22.2\% & 28.4\% & 18.5\% & 13.6\% & 0\% \\

\midrule
\textbf{Destroy Task} & {\tt 20B} & {\tt +Rules} & {\tt 120B} & {\tt +Rules} & {\tt Fleet}\\[1pt]
Success rate
  & 6\% & 0\% & 2\% & 2\% & 95\% \\
Successful turn $\mu$
  & 360.0 & n/a & 295.0 & 221.0 & 244.68 \\
No. turns $\mu$
  & 379.5 & 314.0 & 378.5 & 370.2 & 252.45 \\
Cells visited
  & 122.68 & 89.74 & 144.04 & 146.54 & 80.05 \\
Cells seen
  & 245.86 & 188.04 & 283.26 & 274.24 & 376.35 \\
Ships destroyed
  & 2.6 & 2.1 & 3.0 & 3.0 & 5.95 \\
Ammo used
  & 5.7 & 4.8 & 6.1 & 5.8 & 11.3 \\
Reloads used
  & 1.9 & 1.7 & 1.6 & 2.0 & 4.55 \\
Invalid-action
  & 38.3\% & 33.9\% & 55.1\% & 29.2\% & 0\% \\

\midrule
\textbf{Strait Task} & {\tt 20B} & {\tt +Rules} & {\tt 120B} & {\tt +Rules} & {\tt Fleet}\\[1pt]
Success rate
  & 0\% & 0\% & 0\% & 0\% & 40\% \\
No. turns $\mu$
  & 63.0 & 86.6 & 56.7 & 57.7 & 158.8 \\
Minimum turns
  & 44 & 44 & 44 & 44 & 87 \\
Maximum turns
  & 129 & 178 & 127 & 159 & 200 \\
Invalid-action
  & 47.7\% & 6.7\% & 9.1\% & 6.2\% & 0.0\% \\

\bottomrule
\end{tabular}
\end{table}

\subsubsection{Single-Player Results Discussion}
The \texttt{gpt-oss-20b} model model was able to handle single-ship navigation in the \texttt{avoid\_detection} scenario, with rules boosting exploration coverage, but struggled in other scenarios with multiple ships and actions. \texttt{gpt-oss-120b} model was able to handle the \texttt{avoid\_detection} and \texttt{search\_and\_build} scenarios, with rules providing a minor boost to overall performance and granular metrics, but failed at the other scenarios. \texttt{GPT-5.4} outperformed both open-weight models, maintaining coherent plans across multiple ships and action types and recovering from partial failures. The model still made mistakes, but its errors stemmed more from inefficient coordination or stale assumptions rather than fundamental misunderstanding.

These results suggest that scenario difficulty in PoA is not determined only by map size or number of turns. The sharpest performance drops occur when a scenario requires the model to combine several abilities at once: spatial reasoning under fog of war, memory over many turns, multi-ship coordination, and correct use of the action interface. The \texttt{gpt-oss} models could sometimes perform one of these behaviors in isolation, but struggled when several were required simultaneously. \texttt{GPT-5.4} was more robust across this combination, which suggests that PoA separates simple navigation ability from broader agentic control ability.

\subsubsection{Adversarial Results Discussion}
As shown in Table~\ref{tab:adversarial-treasure-hunt}, {\tt GPT-5.4 Low} won 22.2\% of matches versus 55.6\% for {\tt GPT-5.4 High}, with the rest ending in draws. Nevertheless, their mean final gold was similar (29.4 versus 31.1), yielding a differential of only $-1.7$.

Failures generally occurred after targets had been discovered. Cargo ships pursued merchants using stale coordinates, abandoned targets after losing visibility, or returned too late to unload. Thus, {\tt GPT-5.4 Low} generally understood the immediate state but struggled to maintain long-horizon commitments under partial observability.

\begin{table}[!t]
\centering
\caption{Adversarial Treasure Hunt results.}
\label{tab:adversarial-treasure-hunt}

\setlength{\tabcolsep}{4pt}
\renewcommand{\arraystretch}{1.06}

\begin{tabular}{lcc}
\toprule
\textbf{Treasure Hunt}
  & {\tt 5.4 Low} & {\tt 5.4 High} \\[1pt]
\midrule

Win rate & 22.2\% & 55.6\% \\


Final gold $\mu$ & 29.4 & 31.1\\

Gold differential $\mu$ & $-1.7$ & $+1.7$ \\

\bottomrule
\end{tabular}
\end{table}

\subsection{Qualitative Analyses and Insights}

\subsubsection{\#1: All models are sensitive to harness design}
None of the models were able to interact with PoA very well out-of-the-box, and required a fair amount of engineering of the harnesses to get them into their current state. For example, map representation had a large effect on how well models could reason about PoA. During early experiments, frontier models made many mistakes and often demonstrated that they did not fundamentally understand the game state when presented with an entity summary listing the locations of islands and entities within its vision range; the frontier models would frequently try to move ships onto islands and format actions incorrectly. When we switched to the ASCII board, the error rate went down dramatically, and the models were able to input actions and play the game much more smoothly. However, the opposite was true for the \texttt{gpt-oss} models, which struggled with the ASCII-only \texttt{full} representation. When given the \texttt{viewport} representation, which adds a text list of seen and visited cells, the agents were able to explore more effectively and complete the scenario with much more regularity.

\subsubsection{\#2: Small models struggle to understand the environment}
The {\tt gpt-oss} models have relatively poor performance or cannot do some of the scenarios at all. They often will make repetitive moves back and forth between cells when there is no apparent danger, try to move to a land cell, or fail to move or set actions for all of the ships available to them, effectively wasting turns. Even in the simple avoid detection task, the agent will continue to revisit the same cells when there is no value in repeating movement.

\subsubsection{\#3: Rule extraction can improve performance}
The rule extraction pipeline was able to improve the performance of {\tt gpt-oss} models on the \texttt{avoid\_detection} and the \texttt{search\_and\_build} scenarios. However, in \texttt{strait\_blockade} and \texttt{search\_and\_destroy}, the two open-weight models did not benefit from the rules, likely due to the very low baseline performance. When there was benefit from the use of rules, we saw the granular metrics improve as well. In the \texttt{detection} task, the number of cells seen increased significantly across both model sizes. With a small sample of games, many of the improvements are not statistically significant, but with further data collection, many of these granular stats and the overall success rate improvements may become significant. Extracted rules and significance testing are provided in the supplemental materials.

\subsubsection{\#4: Context management is crucial}

A recurring lesson from developing the PoA harnesses is that context management has a big impact on what the model is able to reason about, what it forgets, and which parts of the game state become salient at decision time. The harness decides not only how much history to keep, but what information should survive once raw turns are removed. These decisions matter because many failures depend on temporal evidence: when an enemy was last seen, whether a ship is still committed to a multi-turn action, which route has already been searched, or whether a blockade plan is becoming stale.

\subsubsection{\#5: Models need steering to infer opponent movement}

The fog-of-war in PoA makes opponent inference a central part of the task. A model cannot rely solely on the currently visible board; it must reason from what was last seen, how long ago it was seen, what routes are possible, and how the opponent is likely to react. In practice, we found that models do not always perform this inference reliably without explicit steering from the harness prompt. For example, in the strait blockade scenario, the commander often treated lack of visibility as indication to keep holding the last known lane, which is a brittle heuristic because an unseen cargo ship may be detouring through the other lane. Performance improved when the commander was instructed to infer the cargo ship's trajectory from sightings, timing, lane geometry, active blockades, and alternate routes, and should try to maintain or regain vision over both lanes when not actively blocking the likely trajectory. This kind of steering tells the model which latent variables matter in the scenario: route uncertainty, time since last sighting, and the strategic value of maintaining vision. Without this guidance, the models often followed a locally reasonable but globally fragile plan.

\section{Future Work}

The PoA environment leaves the door open to many possible directions of development. We plan to develop scenarios in which the optimal solution is known, to better evaluate the turn-by-turn decision-making of agents. The simulator itself could be expanded to include: more ships with different capabilities, unpredictable events or more dangerous weather, or the ability for teams to spy or deceive one another, just to name a few possibilities. More harnesses will be built into PoA, to easily swap them out and evaluate across many different scenarios. Additional metrics will be incorporated that require agents to make predictions about their opponent or environment, and the simulator could be used to validate whether these predictions are correct or not. 

\section{Conclusion}

This work presented the Pirates of America (PoA), an open-source simulated naval environment for evaluating LLM-based agents in an adversarial, partially observable, and resource-constrained setting. PoA combines a configurable game simulator, a suite of single- and multi-agent harnesses, and a collection of scenarios that evaluate different model capabilities. Our experiments with \texttt{gpt-oss-20b}, \texttt{gpt-oss-120b}, and \texttt{GPT-5.4} highlight the different capabilities of these backbone models, and that using a rule extraction pipeline can often improve the granular metrics for each task as well as the overall scenario performance. These results exemplify that agentic performance is a joint product of model and harness, and benchmarks that fail to separate the two risk misattributing failure or improvement to the wrong component.

We release PoA as an extensible open-source platform.
Extensive implementation details, results, demos, and analyses are further provided in the Supplemental Material.

\section*{Acknowledgments}
This paper is based upon work supported in part by the United States Air Force under Contract No. FA8750-21-C-0075. Any opinions, findings and conclusions or recommendations expressed in this material are those of the author(s) and do not necessarily reflect the views of USAF or U.S. Government.

\bibliography{Bibliography-File}


\end{document}